\pdfoutput=1
\documentclass[journal,10pt,letterpaper]{IEEEtran}
\usepackage[T1]{fontenc}
\usepackage{graphicx,fontawesome5}
\usepackage[caption=false,font=footnotesize]{subfig}
\usepackage{booktabs,tabularx,array}
\usepackage{xcolor}
\usepackage{tikz}
\usetikzlibrary{arrows.meta,positioning,fit,calc,backgrounds,shadows.blur,decorations.pathreplacing,patterns.meta,shapes.misc}
\usepackage{cite}
\usepackage{balance}
\usepackage{hyperref}
\usepackage[acronym,nomain,nonumberlist]{glossaries}
\glsdisablehyper %
\newacronym{ai}{AI}{artificial intelligence}
\newacronym{dt}{DT}{digital twin}
\newacronym{hil}{HIL}{hardware-in-the-loop}
\newacronym{ru}{RU}{radio unit}
\newacronym{gpu}{GPU}{graphics processing unit}
\newacronym{oai}{OAI}{OpenAirInterface}
\newacronym{ota}{OTA}{over-the-air}
\newacronym{llm}{LLM}{large language model}
\newacronym{sft}{SFT}{supervised fine-tuning}
\newacronym{iq}{IQ}{in-phase and quadrature}
\newacronym{rf}{RF}{radio frequency}
\newacronym{fpga}{FPGA}{field-programmable gate array}
\newacronym{sdr}{SDR}{software-defined radio}
\newacronym{gnb}{gNB}{next-generation Node B}
\newacronym{ue}{UE}{user equipment}
\newacronym{mcs}{MCS}{modulation and coding scheme}
\newacronym{harq}{HARQ}{hybrid automatic repeat request}
\newacronym{bler}{BLER}{block error rate}
\newacronym{ran}{RAN}{radio access network}
\newacronym{lora}{LoRA}{low-rank adaptation}
\newacronym{cpu}{CPU}{central processing unit}

\usepackage[patch=none]{microtype}
\usepackage{fancyhdr}
\fancypagestyle{plain}{\fancyhf{}\fancyhead[C]{\footnotesize This work has been submitted to the IEEE for possible publication.}\fancyfoot[C]{\thepage}}
\hypersetup{pdftitle={Toward Self-Evolving AI Agents: Wireless Digital Twins as Training Grounds},pdfauthor={Ali Saeizadeh, Pedram Johari, Tommaso Melodia},pdfsubject={Preprint}}
\newcolumntype{Y}{>{\raggedright\arraybackslash}X}
\definecolor{inkblue}{RGB}{32,65,91}
\definecolor{palegray}{RGB}{246,247,249}
\hypersetup{colorlinks=true,linkcolor=inkblue,citecolor=inkblue,urlcolor=inkblue}
\title{Toward Self-Evolving \glsentryshort{ai} Agents:\\ Wireless Digital Twins as Training Grounds}
\author{Ali Saeizadeh, Pedram Johari, and Tommaso Melodia%
\thanks{The authors are with the Institute for Intelligent Networked Systems, Northeastern University, Boston, MA, U.S.A. E-mail: \{saeizadeh.a, p.johari, melodia\}@northeastern.edu.}}
\begin{document}
\maketitle
\pagestyle{plain}
\thispagestyle{plain}

\begin{abstract}
\Gls{ai} agents can write code and run engineering experiments; we propose a framework that trains them to carry lessons from past wireless experiments forward, so they improve on tasks they have not seen.
Wireless network \glspl{dt} give the agent a risk-free environment to try different approaches and learn from the results.
After each experiment, an independent verifier uses measurements from the \gls{dt} to check whether the agent's proposed fix worked.
The verified fixes can become instructions for the agent or examples for updating its model weights.
We evaluate this approach in preliminary experiments on MIRAGE, a software-based wireless channel emulator, and xCHEM, a channel emulator connecting physical radios for \gls{hil} experiments.
In each task, the agent must fix a fault in the network's configuration. A fix passes only if it increases total throughput, preserves fairness, and keeps each user above a minimum data rate.
We fine-tune NVIDIA-Nemotron-3-Nano-4B on verified fixes from training tasks in MIRAGE.
On 35 test tasks with unseen user placements, the original agent passed 11\% and the fine-tuned agent passed 69\%.
In a separate study, we keep the model unchanged and improve its harness, the prompts and tools around the model, with instructions that another AI agent wrote from past training runs.
On 20 test tasks, success rose from 45\% to 75\%.
Finally, we test the fine-tuned model and the improved harness together on physical radios connected through xCHEM. In two matched tests, the combined agent fixed the fault both times, while the original agent ran out of time both times.
\end{abstract}


\glsresetall

\section{Introduction}
\label{sec:introduction}

A student starts a transmission in the radio lab, but the receiver decodes no packets. They place a spectrum analyzer beside the receiver and increase its input attenuation until the displayed signal level stays consistent as they add more attenuation. The analyzer now shows a strong transmission on the expected channel. Could too much power be reaching the receiver? The student adds attenuation at the receiver input and repeats the test. Packets now decode, supporting their suspicion that the receiver was overloaded. Could a wireless \gls{dt} give an \gls{ai} agent the same opportunity to learn from experience?

The student can record that test in their lab notebook. The next time a strong signal accompanies missing packets, experience may prompt them to check for receiver overload before they consult their notes. An agent can carry experience forward in two similar ways. Its \emph{harness}, the software around the model, gives it instructions and notes it can consult during a task and controls which tools and information it can use at each step. Its \emph{weights} determine the strength of connections in its neural network. Training changes those connections and can influence which action the agent chooses.
We call this process \emph{self-evolution} when changes to the harness or weights are retained only after independent evaluation shows that they improve performance while preserving required capabilities.

We focus on agents built around \glspl{llm}, which use tools to interact with their environment.
Our target is a \emph{specialist agent} that reliably solves previously unseen tasks within a defined engineering scope.
The central question is whether checked engineering experience improves the agent's decisions on later tasks.

\gls{ai} agents already combine generation and interaction: ReAct uses observations to revise reasoning and actions~\cite{react2023}.
Persistent improvement also has several precedents: Voyager develops a reusable library of executable skills~\cite{voyager2023}, and STaR between generating solutions, selecting those with correct answers, and fine-tuning~\cite{star2022}.
More recent preprints study the complete agent: WHALE alternates weight updates and harness search~\cite{whale2026}, while VACE checks harness changes with the updated model before subsequent training~\cite{vace2026}.

Wireless research provides close precedents as well.
\Glspl{dt} support proposed generative \gls{ai} approaches to closed-loop network management~\cite{huang2025}.
GENESIS links research objectives to implementation and testbed validation~\cite{genesis2026}.
6GAgentGym combines tool interaction, execution-verified trajectories, \gls{sft}, and reinforcement learning~\cite{agentgym2026}.
Our contribution is to connect two decisions that wireless engineers can test independently. Did a particular change improve the network? And did learning from that experiment help the agent on its next task? MIRAGE~\cite{mirage2026} and xCHEM~\cite{xchem2026} supply controlled wireless channels. To answer both questions, we added scheduling tasks, controls for the agent, and independent measurements of each fix.

\begin{figure*}[t]
\centering
\input{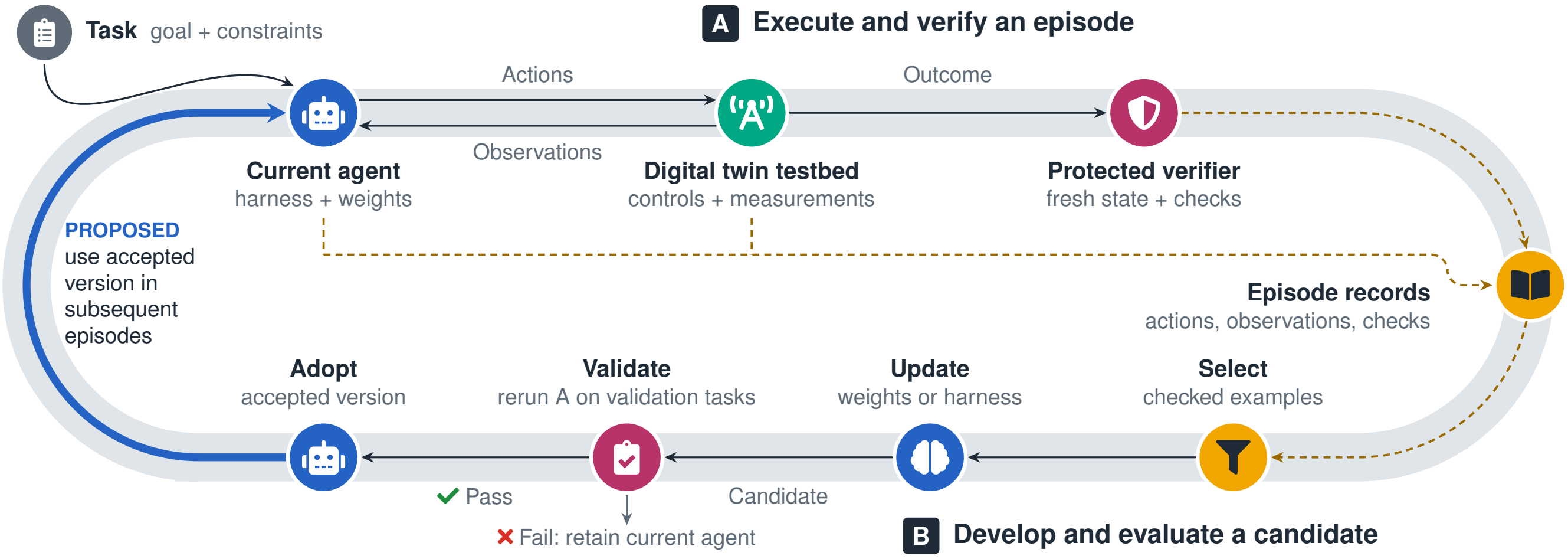}
\colorlet{trk}{mgPanel!55!mgRule}%
\tikzset{%
  stn/.style={mgdisc=#1,minimum size=8mm,draw=white,line width=1.2pt,font=\mgsf\mgsize{11}{11}},%
  ttl/.style={font=\mgbody\bfseries,inner sep=0pt,text height=5.6pt,text depth=1.7pt},%
  sub/.style={font=\mgsmall,text=mgMuted,inner sep=0pt,text height=5.2pt,text depth=1.6pt},%
  onl/.style={font=\mgsmall,text=mgMuted,inner sep=1.2pt},%
  thickret/.style={-{Stealth[length=6pt,width=6.4pt]},draw=mgAgent,line width=2.5pt},%
  phead/.style={anchor=west,inner sep=0pt,font=\mgtitle},%
  pbadge/.style={fill=mgInk,text=white,rounded corners=1.5pt,font=\mgsf\mgsize{8}{8}\bfseries,
    minimum width=4.1mm,minimum height=4.1mm,inner sep=0pt},%
}%
\newcommand\labT[3]{%
  \node[ttl,anchor=north] (#1-t) at ([yshift=-3.2pt]#1.south) {#2};%
  \node[sub,anchor=north] (#1-s) at ([yshift=-1.5pt]#1-t.south) {#3};}%
\newcommand\labB[3]{%
  \node[sub,anchor=south] (#1-s) at ([yshift=3.2pt]#1.north) {#3};%
  \node[ttl,anchor=south] (#1-t) at ([yshift=1.5pt]#1-s.north) {#2};}%
\hyphenpenalty=10000
\begin{tikzpicture}[font=\mgbody,text=mgInk]
\def\xl{2.15}\def\xr{15.15}\def\yt{4.84}\def\yb{.98}\def\R{1.93}\def\yc{2.91}
\draw[trk,line width=5.4mm] (\xl,\yb)--(\xr,\yb) arc[start angle=-90,end angle=90,radius=\R]
   --(\xl,\yt) arc[start angle=90,end angle=270,radius=\R]--cycle;
\node[stn=mgAgent] (agent) at (3.55,\yt) {\faRobot};
\node[stn=mgTwin] (twin) at (8.35,\yt) {\faBroadcastTower};
\node[stn=mgVerify] (ver) at (12.75,\yt) {\faIcon{shield-alt}};
\node[stn=mgRecord,text=mgInk] (rec) at (\xr+\R,\yc) {\faBookOpen};
\node[stn=mgRecord,text=mgInk] (sel) at (13.75,\yb) {\faFilter};
\node[stn=mgAgent] (upd) at (10.35,\yb) {\faBrain};
\node[stn=mgVerify] (val) at (6.95,\yb) {\faClipboardCheck};
\node[stn=mgAgent] (adopt) at (3.55,\yb) {\faRobot};
\labT{agent}{Current agent}{harness + weights}
\labT{twin}{Digital twin testbed}{controls + measurements}
\labT{ver}{Protected verifier}{fresh state + checks}
\labB{sel}{Select}{checked examples}
\labB{upd}{Update}{weights or harness}
\labB{val}{Validate}{rerun A on validation tasks}
\labB{adopt}{Adopt}{accepted version}
\draw[mgarrow] (agent.20)--(twin.160);
\draw[mgarrow] (twin.200)--(agent.340);
\node[onl,anchor=south] at (5.95,\yt+.29) {Actions};
\node[onl,anchor=north] at (5.95,\yt-.29) {Observations};
\draw[mgarrow] (twin)--(ver);
\node[onl,anchor=south] at (10.55,\yt+.29) {Outcome};
\draw[mgrecord] (ver.east)--(\xr,\yt) arc[start angle=90,end angle=12,radius=\R];
\draw[mgrecord] (\xr,\yc)++(-12:\R) arc[start angle=-12,end angle=-90,radius=\R]--(sel.east);
\draw[mgarrow] (sel)--(upd);
\node[onl,anchor=north] at (8.65,\yb-.29) {Candidate};
\draw[mgarrow] (val)--(adopt);
\node[onl,anchor=north] at (5.25,\yb-.29) {\mgcheck\ Pass};
\draw[mgarrow] (upd)--(val);
\draw[thickret] (adopt.west)--(\xl,\yb) arc[start angle=270,end angle=90,radius=\R]--(agent.west);
\node[anchor=west,align=left,font=\mgsmall,inner sep=0pt] at (\xl-\R+.42,\yc)
  {\textcolor{mgAgent}{\mgkicker{Proposed}}\\use accepted\\version in\\subsequent\\episodes};
\draw[mgrecord,-] (agent-s.south)++(0,-2pt)--(3.55,3.25);
\draw[mgrecord,-] (twin-s.south)++(0,-2pt)--(8.35,3.25);
\draw[mgrecord,rounded corners=5pt] (3.55,3.25)--(16.15,3.25)--(16.15,\yc)--(rec.west);
\node[ttl,anchor=south east] (rec-t) at (15.97,\yc-.24) {Episode records};
\node[sub,anchor=north east] at ([yshift=-1.5pt]rec-t.south east) {actions, observations, checks};
\node[stn=mgMuted,minimum size=6.6mm,font=\mgsf\mgsize{9}{9}] (task) at (.42,5.74) {\faClipboardList};
\node[anchor=west,inner sep=0pt,font=\mgbody] at ([xshift=3pt]task.east) {\textbf{Task}\ \ \textcolor{mgMuted}{\mgsmall goal + constraints}};
\draw[mgarrow,rounded corners=4pt] (task.south) to[out=-90,in=155] ([xshift=-1pt]agent.north west);
\node[pbadge] (bA) at (8.0,5.84) {A};
\node[phead] at ([xshift=4pt]bA.east) {Execute and verify an episode};
\node[pbadge] (bB) at (10.25,.1) {B};
\node[phead] at ([xshift=4pt]bB.east) {Develop and evaluate a candidate};
\draw[mgarrow,draw=mgMuted] (val.south)--++(0,-.34) node[anchor=north,inner sep=1pt,font=\mgsmall,text=mgMuted]
   {\mgcross\ Fail: retain current agent};
\end{tikzpicture}
\caption{Two decisions link an experiment to the next version of the agent. Panel A checks whether a fix worked. Panel B tests whether changing the agent helps on held-out validation tasks. Dashed arrows carry experiment records. The thick arrow shows the proposed use of an accepted update in later episodes. Separate final tests measure performance after selection.}
\label{fig:architecture}
\end{figure*}

We first study two ways of carrying experience forward in MIRAGE. In one study, we fine-tune the model and select a version on separate validation tasks. In the other, we keep the model unchanged and give it written instructions that another AI agent drew from past training runs. We then test the two changes together on physical radios. Developers guided each step of both studies; running the loop in \autoref{fig:architecture} without them is the longer-term goal.

\section{From an Attempt to Reusable Experience}
\label{sec:architecture}

\subsection{A task loop grounded in measurements}

A task specifies an objective, initial conditions, permitted actions, and success conditions.
An episode is one bounded run, potentially including corrective attempts.
Here, the episode record contains tool calls, observations, artifact versions, and independently checked outcomes.
In Panel A of \autoref{fig:architecture}, the agent acts and revises its approach, while the harness enforces time, action, and tool-call limits.

Our running example permits scheduling changes to increase throughput subject to fairness.
A fix that starves a user fails, even if total throughput rises. Either way, the record keeps the executed actions and their measured consequences.

Even when the network accepts a new scheduling setting, the agent still needs to know what happened to each user's rate. A protected verifier takes fresh measurements and ties them to that run: the agent can inspect and change permitted settings, but only the verifier assigns the outcome, so its judgment is only as good as what it measures.

\subsection{Turning episodes into training examples}

We propose two complementary ways to collect demonstrations.
In \emph{feedback-guided correction}, a teacher model or expert inspects an unsuccessful run and proposes a fix.
The correction becomes a demonstration only after execution and independent checks.
In \emph{multiple-solution sampling}, the teacher makes several attempts from the same initial state under a fixed budget.
Passing runs are ranked using declared quality criteria, and a small, diverse subset is retained.
Successful-sample selection is also used in WHALE~\cite{whale2026}; our proposed selection additionally requires every engineering constraint to pass.

\begin{figure}[t]
\centering
\input{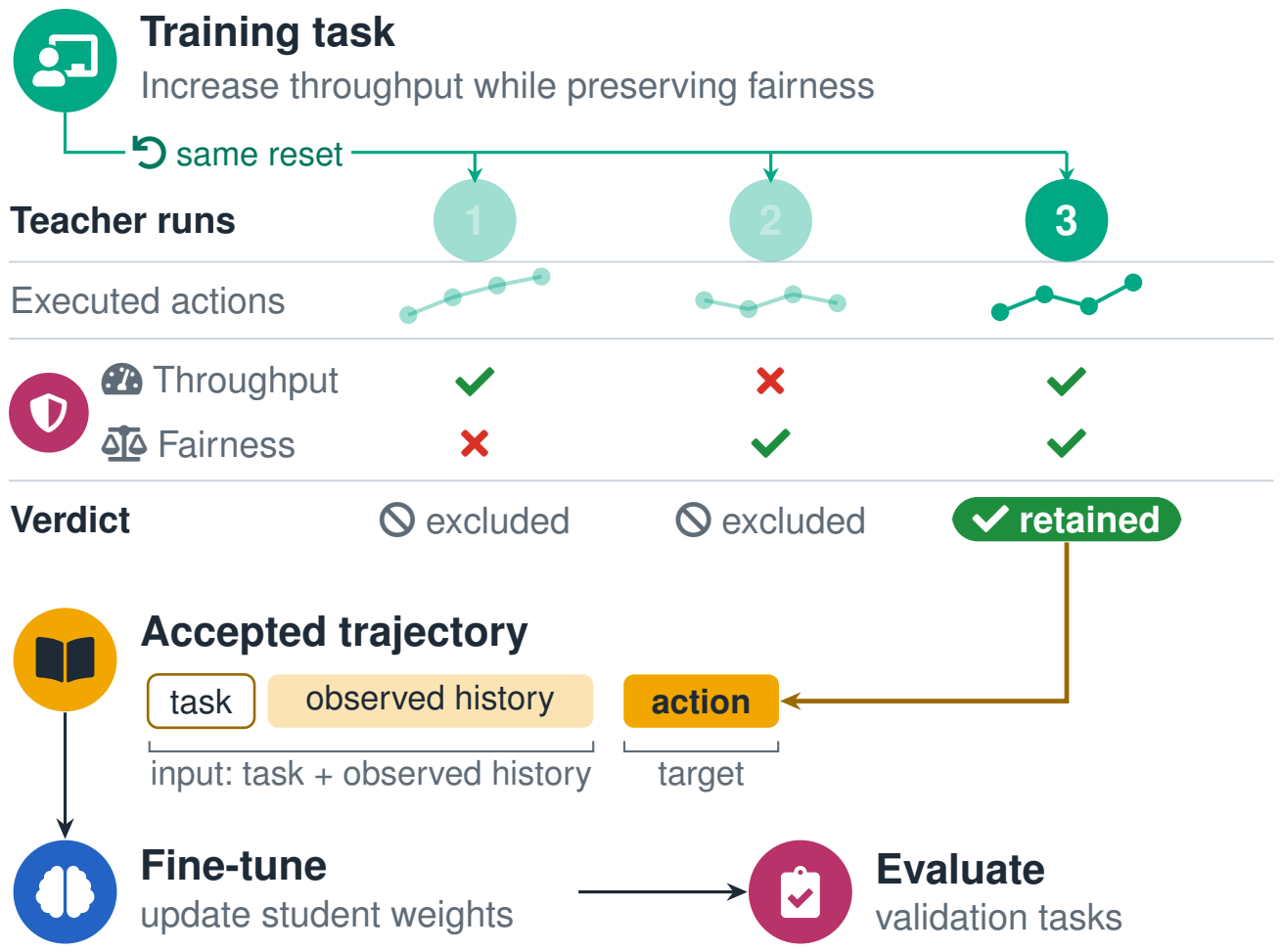}
\begin{tikzpicture}[font=\mgbody,text=mgInk,
  trace/.style={draw=#1,line width=.75pt,line join=round,mark=*,
    mark size=1.35pt,mark options={fill=#1,draw=#1}},
  rowlab/.style={anchor=west,font=\mgsmall,text=mgMuted,inner sep=0pt},
  rundisc/.style={mgdisc=#1,minimum size=5.6mm,font=\mgsf\mgsize{8}{8}\bfseries},
  faded/.style={opacity=.38},
  ]
\def\xa{3.15}\def\xb{5.15}\def\xc{7.15}
\node[mgdisc=mgTwin] (teach) at (0.38,0) {\faChalkboardTeacher};
\node[anchor=west,align=left,inner sep=0pt] at (0.88,0)
  {{\mgsf\mgsize{8}{9.5}\bfseries Training task}\\[1pt]
   {\mgsmall\color{mgMuted}Increase throughput while preserving fairness}};
\draw[mgTwin,line width=.6pt] (\xa,-0.62) -- (\xc,-0.62);
\draw[mgTwin,line width=.6pt] (0.38,-0.35) |- (\xa,-0.62);
\foreach \x in {\xa,\xb,\xc} \draw[mgTwin,line width=.6pt,-{Stealth[length=3pt,width=3pt]}] (\x,-0.62) -- (\x,-0.83);
\node[fill=white,inner sep=1.5pt,font=\mgtiny,text=mgTwinDeep] at (1.55,-0.62) {\faUndo\ same reset};
\node[rowlab] at (0,-1.08) {\textbf{\color{mgInk}Teacher runs}};
\node[rowlab] at (0,-1.62) {Executed actions};
\node[mgdisc=mgVerify,minimum size=5.4mm,font=\mgsf\mgsize{7.5}{7.5}] (ver) at (0.27,-2.38) {\faIcon{shield-alt}};
\node[rowlab] at (0.62,-2.17) {\faIcon{tachometer-alt}\ Throughput};
\node[rowlab] at (0.62,-2.59) {\faBalanceScale\ Fairness};
\node[rowlab] at (0,-3.1) {\textbf{\color{mgInk}Verdict}};
\draw[mgRule,line width=.35pt] (0,-1.36) -- (8.55,-1.36);
\draw[mgRule,line width=.35pt] (0,-1.88) -- (8.55,-1.88);
\draw[mgRule,line width=.35pt] (0,-2.84) -- (8.55,-2.84);
\begin{scope}[faded]
  \node[rundisc=mgTwin] at (\xa,-1.08) {1};
  \draw[trace=mgTwin] plot coordinates {(\xa-.45,-1.72) (\xa-.15,-1.6) (\xa+.15,-1.52) (\xa+.45,-1.46)};
\end{scope}
\node at (\xa,-2.17) {\mgcheck};
\node at (\xa,-2.59) {\mgcross};
\node[font=\mgsmall,text=mgMuted] at (\xa,-3.1) {\faBan\ excluded};
\begin{scope}[faded]
  \node[rundisc=mgTwin] at (\xb,-1.08) {2};
  \draw[trace=mgTwin] plot coordinates {(\xb-.45,-1.62) (\xb-.15,-1.68) (\xb+.15,-1.58) (\xb+.45,-1.64)};
\end{scope}
\node at (\xb,-2.17) {\mgcross};
\node at (\xb,-2.59) {\mgcheck};
\node[font=\mgsmall,text=mgMuted] at (\xb,-3.1) {\faBan\ excluded};
\node[rundisc=mgTwin] at (\xc,-1.08) {3};
\draw[trace=mgTwin] plot coordinates {(\xc-.45,-1.7) (\xc-.15,-1.58) (\xc+.15,-1.66) (\xc+.45,-1.5)};
\node at (\xc,-2.17) {\mgcheck};
\node at (\xc,-2.59) {\mgcheck};
\node[fill=mgPass,text=white,rounded corners=5pt,font=\mgsmall\bfseries,inner xsep=4pt,inner ysep=1.6pt] (keep) at (\xc,-3.1) {\faCheck\ retained};
\node[mgdisc=mgRecord,text=mgInk] (book) at (0.38,-4.05) {\faBookOpen};
\node[anchor=west,align=left,inner sep=0pt] at (0.88,-3.88) {\mgsf\mgsize{8}{9.5}\bfseries Accepted trajectory};
\begin{scope}[every node/.style={inner sep=0pt,font=\mgtiny,rounded corners=2pt,minimum height=0.36cm}]
  \node[draw=mgRecordDeep,line width=.5pt,fill=white,minimum width=0.72cm] (tk) at (1.3,-4.33) {task};
  \node[fill=mgRecord!30,minimum width=2.2cm] (hist) at (2.85,-4.33) {observed history};
  \node[fill=mgRecord,minimum width=1.05cm,font=\mgtiny\bfseries] (act) at (4.68,-4.33) {action};
\end{scope}
\draw[mgMuted,line width=.4pt] (0.95,-4.6) -- ++(0,-0.07) -- (3.95,-4.67) -- ++(0,0.07);
\node[font=\mgtiny,text=mgMuted] at (2.45,-4.84) {input: task + observed history};
\draw[mgMuted,line width=.4pt] (4.16,-4.6) -- ++(0,-0.07) -- (5.2,-4.67) -- ++(0,0.07);
\node[font=\mgtiny,text=mgMuted] at (4.68,-4.84) {target};
\draw[mgflow=mgRecordDeep,line width=.9pt] (keep.south) |- (act.east);
\node[mgdisc=mgAgent] (ft) at (0.38,-5.62) {\faBrain};
\node[anchor=west,align=left,inner sep=0pt] at (0.88,-5.62)
  {{\mgsf\mgsize{8}{9.5}\bfseries Fine-tune}\\{\mgsmall\color{mgMuted}update student weights}};
\node[mgdisc=mgVerify] (ev) at (5.35,-5.62) {\faClipboardCheck};
\node[anchor=west,align=left,inner sep=0pt] at (5.85,-5.62)
  {{\mgsf\mgsize{8}{9.5}\bfseries Evaluate}\\{\mgsmall\color{mgMuted}validation tasks}};
\draw[mgarrow] (book.south) -- (ft.north);
\draw[mgarrow] (3.85,-5.62) -- (ev.west);
\end{tikzpicture}
\caption{Three attempts start from the same configuration. One raises throughput at the expense of fairness, and another misses the throughput target. Only the third passes both checks. Its observations become training inputs and its actions become examples for the student model. This is an illustrative case.}
\label{fig:trace}
\end{figure}

In the radio lab, seeing a strong signal gives the student a reason to suspect overload. Seeing packets decode after reducing the receiver input level provides a stronger basis for that diagnosis. A failed attempt can serve the same purpose in a training example. It gives the model the observations that led to the checked correction. During supervised training, the student model sees the task and interaction history and learns to predict the checked correction. Tool readings are part of the evidence available to the student model. \autoref{fig:trace} illustrates how the same starting point can yield several attempts but only one usable demonstration.

\subsection{A learning loop with an adoption decision}

Panel B of \autoref{fig:architecture} uses selected records to update weights or revise the harness.
The candidate then repeats the task loop on held-out validation scenarios.
Verification checks one outcome; validation assesses whether a candidate improves on the current agent and preserves required capabilities within a resource budget.
A rejected candidate leaves the current version unchanged.
Final-test scenarios remain outside both training and candidate selection.

In \emph{offline specialization}, demonstrations are collected first and training uses that fixed dataset.
This is the regime used in the first study.
In \emph{online adaptation}, newly collected experience informs later updates, potentially between batches of episodes.
Online learning can remain within a controlled testbed, with human guidance.
The return path represents this extension; training records must remain separate from independent evaluation.

\begin{table*}[t]
\caption{Two adaptive components: harness and model weights. The MIRAGE experiments evaluate a weight update and experience-derived instructions with frozen weights.}
\label{tab:levers}
\centering\small
\begin{tabularx}{\textwidth}{@{}p{1.65cm}YYY@{}}
\toprule
Component & What changes & Engineering example & Controlled comparison \\
\midrule
Harness & Instructions, reusable procedures, tool descriptions, and context management & Measure the baseline and inspect every user's throughput before accepting a scheduling change & Same model, context budget, tool capabilities, and verifier \\
\addlinespace
Weights & Trainable model parameters, such as a low-rank adapter & Learn to select scheduling controls and revise changes that violate fairness & Same base checkpoint, harness, tools, and evaluation budget; report training data and compute \\
\bottomrule
\end{tabularx}
\end{table*}

\section{What Changes When the Agent Learns?}
\label{sec:levers}

\autoref{tab:levers} separates changes to working procedures and model parameters so that their effects can be tested.

\subsection{Harness: a better working procedure}

The harness includes instructions, reusable procedures, tool descriptions, context management, and execution rules.
Execution records can reveal missing measurements, repeated unsuccessful actions, or premature claims of success, guiding revisions without changing model weights.
For the throughput example, a revision might require measuring the baseline before changing a configuration, tracking settings already tested in the \gls{dt}, or checking each user's throughput before declaring success.
GEPA provides a precedent for proposing prompt revisions from execution traces and evaluator feedback~\cite{gepa2026}.

An agent may take notes while it works. In our studies those notes were cleared between independent tasks. Written instructions serve a different purpose: they carry lessons from past tasks, distilled by another AI agent, that the tested agent can consult on each new fix. Section~\ref{sec:harness-experiment} tests such instructions with the same model, tools, permissions, and verifier.

\subsection{Weights: learning from digital twin experience}

Weight updates encode checked experience in the model parameters.
For supervised learning, the training target is an accepted action conditioned on the task and preceding interaction history.

In the first study, a teacher interacted with a MIRAGE-based testbed to generate demonstrations, which were independently checked before being used for \gls{sft} of a locally hostable student model.
The student learned to predict accepted actions from the task and interaction history, while the harness and tool interface remained fixed.
The evaluation asks whether the resulting specialization improves verified task outcomes at an acceptable cost, including demonstration collection and training.
Repeated learning from the student's own experience remains future work.

\section{Wireless Testbeds as Training Grounds}
\label{sec:platforms}

\Glspl{dt} provide repeatable environments for observing the consequences of an agent's actions, with the potential to scale training at a lower cost than collecting comparable experience from physical networks.
Their value for learning depends on which behaviors they represent and which checks they support.
MIRAGE and xCHEM offer complementary channel-emulation foundations; neither alone constitutes the complete agent-training environment proposed here.

\subsection{MIRAGE: wireless experiments entirely in software}

MIRAGE enables wireless \glspl{dt} that run entirely in software, without physical radios~\cite{mirage2026}.
It connects software 5G base stations and users, applying modeled wireless channel effects directly to the \gls{iq} samples they exchange.
Its \gls{gpu}-accelerated processing supports real-time operation within the tested workload limits, allowing the protocol stacks to transmit and receive traffic as an experiment runs.

Agents receive feedback from the running software stack without dedicated radios per instance.
Agreement with physical networks depends on channel models and hardware differences.
Concurrency remains compute-limited, and experiment costs include resets and failed attempts.

\begin{figure}[t]
\centering
\input{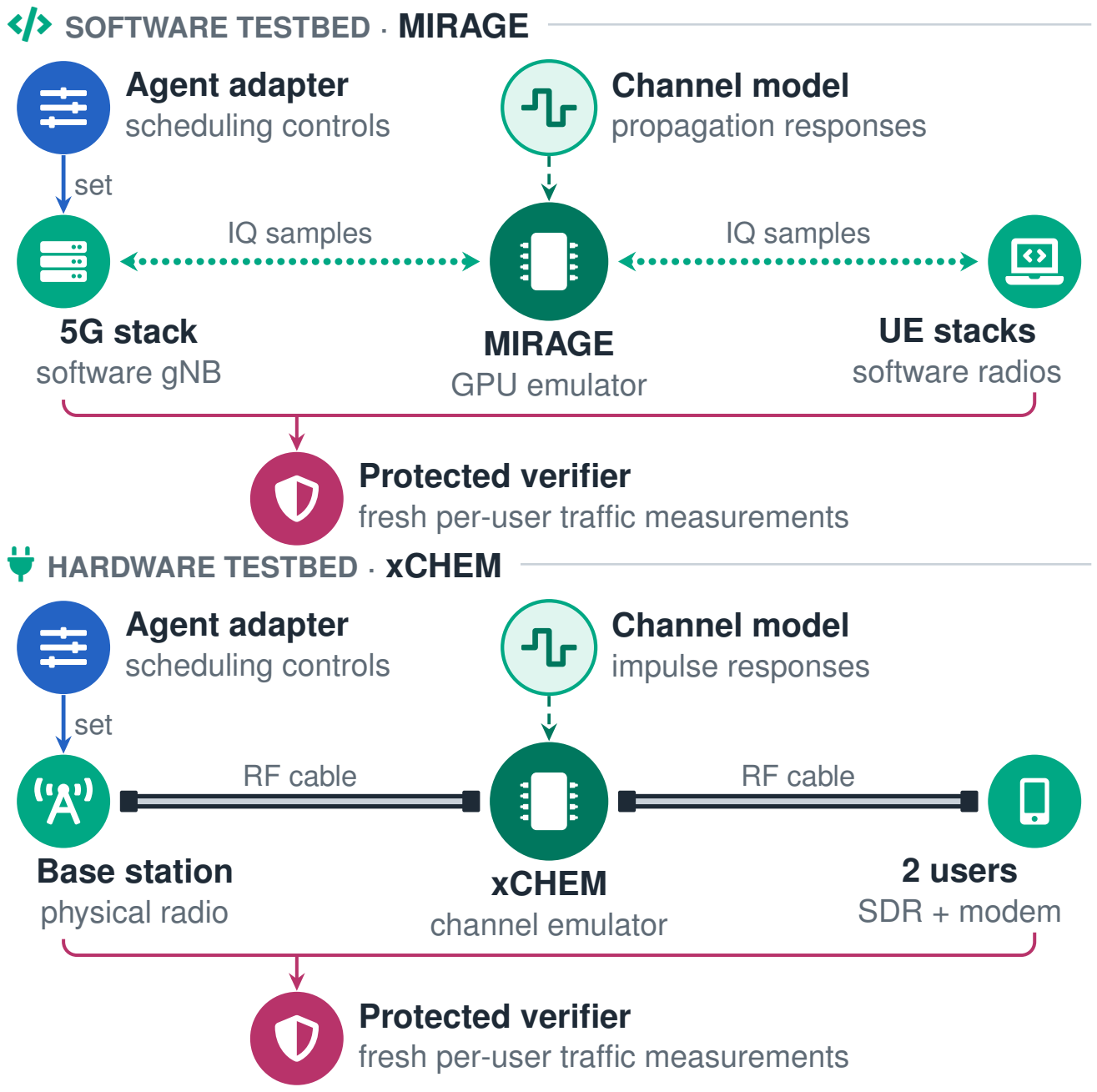}
\begin{tikzpicture}[font=\mgbody,text=mgInk]
\tikzset{
  d/.style={mgdisc=#1,minimum size=7.4mm,font=\mgsf\mgsize{10.5}{10.5}},
  dhero/.style={mgdisc=mgTwinDeep,minimum size=9.4mm,font=\mgsf\mgsize{13}{13}},
  dchan/.style={circle,draw=mgTwin,line width=.8pt,fill=mgTwinTint,text=mgTwinDeep,
    minimum size=7.4mm,inner sep=0pt,font=\mgsf\mgsize{10}{10}},
  lab/.style={align=center,inner sep=1pt,font=\mgbody},
  labr/.style={align=left,anchor=west,inner sep=1pt,font=\mgbody},
  iq/.style={draw=mgTwin,line width=1.6pt,line cap=round,dash pattern=on 0pt off 2.5pt,
    {Stealth[length=4pt,width=4.4pt]}-{Stealth[length=4pt,width=4.4pt]}},
  rf/.style={draw=mgInk,line width=1pt,double=mgRule,double distance=1.3pt},
  feed/.style={-{Stealth[length=4pt,width=3.6pt]},draw=mgTwinDeep,line width=.7pt,
    dash pattern=on 2.4pt off 1.6pt},
  set/.style={-{Stealth[length=4pt,width=3.6pt]},draw=mgAgent,line width=.9pt},
  meas/.style={draw=mgVerify,line width=.75pt,rounded corners=3pt},
  measa/.style={meas,-{Stealth[length=4pt,width=3.6pt]}},
  linklab/.style={font=\mgtiny,text=mgMuted,inner sep=1pt},
}
\newcommand{\sub}[1]{{\mgsmall\color{mgMuted}#1}}
\newcommand{\plug}[1]{\fill[mgInk,rounded corners=.4pt] ($#1+(-.07,-.085)$) rectangle ++(.14,.17);}
\newcommand{\kicker}[4]{%
  \node[anchor=west,inner sep=0pt,font=\mgsf\mgsize{6.5}{7.6}\bfseries,text=mgMuted] (k) at (0,#1)
    {\textcolor{mgTwin}{\mgsize{8}{8}#2}\hspace{3pt}\MakeUppercase{#3}\,\,·\,\,{\mgsize{7.5}{8}\color{mgInk}#4}};
  \draw[mgRule,line width=.5pt] ([xshift=4pt]k.east) -- (8.6,#1);}

\begin{scope}
\kicker{0}{\faCode}{Software testbed}{MIRAGE}
\node[d=mgAgent] (A) at (.45,-.66) {\faSlidersH};
\node[labr] at ([xshift=2pt]A.east) {\textbf{Agent adapter}\\\sub{scheduling controls}};
\node[dchan] (C) at (4.3,-.66) {\faWaveSquare};
\node[labr] at ([xshift=2pt]C.east) {\textbf{Channel model}\\\sub{propagation responses}};
\node[d=mgTwin] (B) at (.45,-1.88) {\faServer};
\node[dhero] (E) at (4.3,-1.88) {\faMicrochip};
\node[d=mgTwin] (U) at (8.15,-1.88) {\faLaptopCode};
\node[lab,anchor=north west] (Bl) at ([xshift=-2.6mm,yshift=-1pt]B.south) {\textbf{5G stack}\\\sub{software gNB}};
\node[lab,anchor=north] (El) at ([yshift=-1pt]E.south) {\textbf{MIRAGE}\\\sub{GPU emulator}};
\node[lab,anchor=north east] (Ul) at ([xshift=2.6mm,yshift=-1pt]U.south) {\textbf{UE stacks}\\\sub{software radios}};
\draw[iq] ([xshift=2pt]B.east) -- node[linklab,above=1pt]{IQ samples} ([xshift=-2pt]E.west);
\draw[iq] ([xshift=2pt]E.east) -- node[linklab,above=1pt]{IQ samples} ([xshift=-2pt]U.west);
\draw[set] (A) -- node[linklab,right=1pt]{set} (B);
\draw[feed] (C) -- (E);
\node[d=mgVerify] (V) at (2.3,-3.76) {\faIcon{shield-alt}};
\node[labr] at ([xshift=2pt]V.east) {\textbf{Protected verifier}\\\sub{fresh per-user traffic measurements}};
\draw[meas] ([yshift=-1pt]Bl.south -| B) |- (V.north |- 0,-3.10) -| ([yshift=-1pt]Ul.south -| U);
\draw[measa] (V.north |- 0,-3.10) -- (V);
\end{scope}

\begin{scope}[yshift=-4.28cm]
\kicker{0}{\faPlug}{Hardware testbed}{xCHEM}
\node[d=mgAgent] (A) at (.45,-.66) {\faSlidersH};
\node[labr] at ([xshift=2pt]A.east) {\textbf{Agent adapter}\\\sub{scheduling controls}};
\node[dchan] (C) at (4.3,-.66) {\faWaveSquare};
\node[labr] at ([xshift=2pt]C.east) {\textbf{Channel model}\\\sub{impulse responses}};
\node[d=mgTwin] (B) at (.45,-1.88) {\faBroadcastTower};
\node[dhero] (E) at (4.3,-1.88) {\faMicrochip};
\node[d=mgTwin] (U) at (8.15,-1.88) {\faIcon{mobile-alt}};
\node[lab,anchor=north west] (Bl) at ([xshift=-2.6mm,yshift=-1pt]B.south) {\textbf{Base station}\\\sub{physical radio}};
\node[lab,anchor=north] (El) at ([yshift=-1pt]E.south) {\textbf{xCHEM}\\\sub{channel emulator}};
\node[lab,anchor=north east] (Ul) at ([xshift=2.6mm,yshift=-1pt]U.south) {\textbf{2 users}\\\sub{SDR + modem}};
\draw[rf] ([xshift=4pt]B.east) -- node[linklab,above=2pt]{RF cable} ([xshift=-4pt]E.west);
\draw[rf] ([xshift=4pt]E.east) -- node[linklab,above=2pt]{RF cable} ([xshift=-4pt]U.west);
\plug{([xshift=4pt]B.east)}\plug{([xshift=-4pt]E.west)}
\plug{([xshift=4pt]E.east)}\plug{([xshift=-4pt]U.west)}
\draw[set] (A) -- node[linklab,right=1pt]{set} (B);
\draw[feed] (C) -- (E);
\node[d=mgVerify] (V) at (2.3,-3.76) {\faIcon{shield-alt}};
\node[labr] at ([xshift=2pt]V.east) {\textbf{Protected verifier}\\\sub{fresh per-user traffic measurements}};
\draw[meas] ([yshift=-1pt]Bl.south -| B) |- (V.north |- 0,-3.10) -| ([yshift=-1pt]Ul.south -| U);
\draw[measa] (V.north |- 0,-3.10) -- (V);
\end{scope}
\end{tikzpicture}
\caption{Two ways to run the same kind of scheduling experiment. MIRAGE~\cite{mirage2026} connects software stacks by exchanging \gls{iq} samples. xCHEM~\cite{xchem2026} connects physical radios through controlled \gls{rf} channels. Dashed arrows supply channel responses. In both settings an independent verifier measures each user's rate. The exploratory hardware runs used pass-through channels.}
\label{fig:testbed}
\end{figure}

\subsection{xCHEM: experiments with real radios}

xCHEM places programmable \gls{rf} channels between physical radios over cabled connections~\cite{xchem2026}.
The emulator can vary how signals arrive at each radio, including their strength, delay, and Doppler shift. This lets engineers repeat a channel condition while observing how actual equipment responds. The number of connected radios and the channel effects the emulator can reproduce limit the scenarios available. Our initial hardware test used fixed gains and pass-through channels (Section~\ref{sec:xchem-evaluation}).

\subsection{Connecting the testbeds to the agent}

MIRAGE and xCHEM provide controlled wireless channels, but using them for agent training requires additional software to manage experiments and check their outcomes.
As shown in \autoref{fig:testbed}, the agent needs tools to inspect and change permitted network settings.
The training environment must also define tasks, record software or hardware configurations, restore the initial conditions between episodes, and independently measure whether each task succeeds.
We implemented these components for MIRAGE scheduling and added a hardware interface for the exploratory xCHEM evaluation.

The learning process can use either testbed, but each requires suitable controls and independent checks. Reusing the process does not establish transfer.

\begin{figure}[t]
\centering
\input{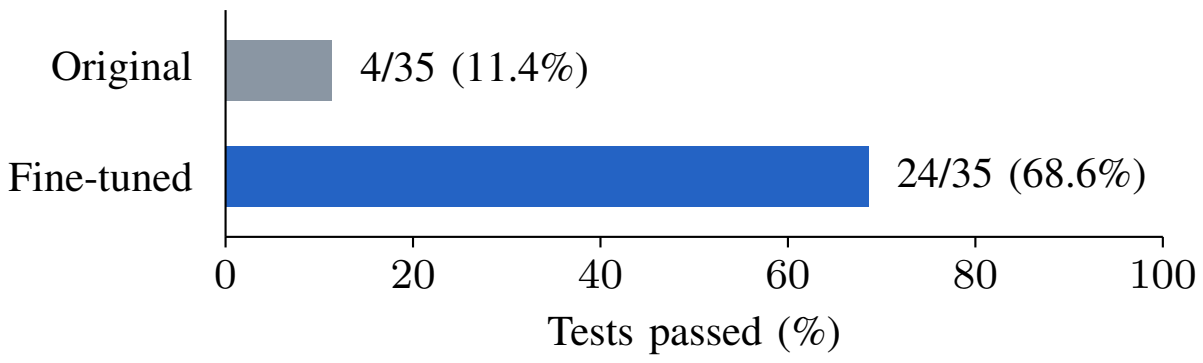}
\begin{tikzpicture}[x=0.062cm,y=1cm,font=\footnotesize]
\fill[mgBase] (0,1.05) rectangle (11.4,1.45);
\fill[mgAgent] (0,0.35) rectangle (68.6,0.75);
\node[anchor=east] at (-1.5,1.25) {Original};
\node[anchor=east] at (-1.5,0.55) {Fine-tuned};
\node[anchor=west] at (12.4,1.25) {4/35 (11.4\%)};
\node[anchor=west] at (69.6,0.55) {24/35 (68.6\%)};
\draw (0,0.15) -- (0,1.65);
\draw (0,0.15) -- (100,0.15);
\foreach \t in {0,20,...,100} \draw (\t,0.15) -- (\t,0.08) node[below=-1pt] {$\t$};
\node at (50,-0.5) {Tests passed (\%)};
\end{tikzpicture}
\caption{Fine-tuning raised success across 35 matched tests from 11.4\% to 68.6\%. It retained all four original passes and added 20, a paired gain of 57.1 percentage points (descriptive 95\% interval 37.8--74.1, from resampling the nine placements). Every pass came on the first submission.}
\label{fig:pilot}
\end{figure}

\section{Weight Specialization in MIRAGE}
\label{sec:evaluation}

\subsection{Shared task and evaluation protocol}
\label{sec:shared-protocol}

The weight and harness studies used the same MIRAGE scheduling task, with one cell and two users.
Each task began from a deployment whose scheduling configuration was not optimized or contained errors. For example, the maximum \gls{mcs} could be capped below what the channel supports, restricting the base station to a transmission rate too conservative for the channel. A task combined one such fault with one user placement, the users' positions in the emulated channel, and one traffic regime; a matched pair ran both agents on the same task. The agent could adjust seven controls governing transmission rates, retransmissions, and link adaptation. Each change restarted the network. Traffic, channel conditions, and scoring were held constant so that the starting configuration provided a baseline for the fix.

A fix had to clear three thresholds: total throughput at least 10\% above baseline, at least 1 Mbit/s for each user, and a Jain fairness index of at least 0.90, where one means equal user rates~\cite{jain1984}. An independent verifier checked the applied settings and measured both users' rates again.

For each comparison we ran both agents on the same instance with the same tools, model inference settings, and limits, resetting the network and measuring a fresh baseline each time. Both studies used NVIDIA-Nemotron-3-Nano-4B and allowed up to 14 actions, four configuration changes, six measurements, and two submissions within a nominal 20-minute agent budget. Each agent worked without human rescue or memory from earlier tasks. A second submission was an opportunity to correct a fix. A rerun after an infrastructure fault repeated the comparison for both agents.

\subsection{Demonstrations, training, and selection}

Before collecting demonstrations, we verified that a reference fix worked and that the checks caught stale measurements, unauthorized changes, and fixes that starved a user. We assigned different user placements to training, validation, and testing: 18, five, and nine placements, respectively, each scheduled under two traffic regimes.

A larger teacher model (NVIDIA-Nemotron-3.5-Lightning-30B-A3B) received a guide to the scheduling controls. Of its 72 runs, 48 met the selection criteria, covering 16 training placements. These supplied 217 examples of actions or responses for the student model to predict from the preceding interaction. We removed the teacher's guide before training, although references to it remained in some messages.

We fine-tuned a small set of adapter parameters in one training run on an H100. To decide when to stop, we tested three saved versions on ten validation tasks. The earliest solved nine tasks on the first submission. The other two solved all ten, compared with four for the original model. The second and third versions tied, and our rule favored the earlier of the two, so we froze the second version for the final test.

\subsection{Paired test and preliminary result}

We scheduled 36 matched comparisons with the same harness. The agents encountered new user placements drawn from the test split, but the fault mechanisms were familiar from training. The executed scenarios covered nine placements unevenly. Seven pairs affected by infrastructure faults were rerun for both agents. One pair still lacked a valid result for the original agent and was excluded. Loss of measurements caused by an agent counted as a failure.

Across the 35 valid pairs, fine-tuning raised success from 4/35 to 24/35 (\autoref{fig:pilot}). All four original successes were retained, and every successful fix passed on its first submission. The paired gain was 57.1 percentage points. Resampling the nine executed placements, keeping runs from each placement together, gave a descriptive 95\% interval of 37.8--74.1 points.

Failure modes differed. The original agent ran out of actions in ten tasks and out of time in eight before submitting a configuration. The fine-tuned agent reached neither limit, although some of its fixes still failed the throughput or fairness check.

\subsection{Recorded behavior, timing, and resources}

The fine-tuned agent often returned to the same fix. In 26 of its 43 recorded test episodes it changed the configuration just once. In 21 of those 26 it chose the same link-adaptation setting. This pattern leaves an important question open: how would the agent respond to an unfamiliar fault?

Median episode duration fell from 837 to 450 seconds across the valid pairs, including reset and completion but excluding time spent on infrastructure reruns. Some operations continued past the nominal agent deadline. In the one successful run affected, the measurement finished on time and the configuration check finished 5.2 seconds late. A strict end-to-end deadline would therefore need a separate evaluation.

Generating demonstrations took 0.205 H100 request-hours, and fine-tuning took 0.143 H100 GPU-hours. Validation and final testing added 0.032 and 0.090 request-hours, respectively. Request-hours count time spent serving model calls; idle serving time and developer effort are excluded.

\begin{figure}[t]
\centering
\input{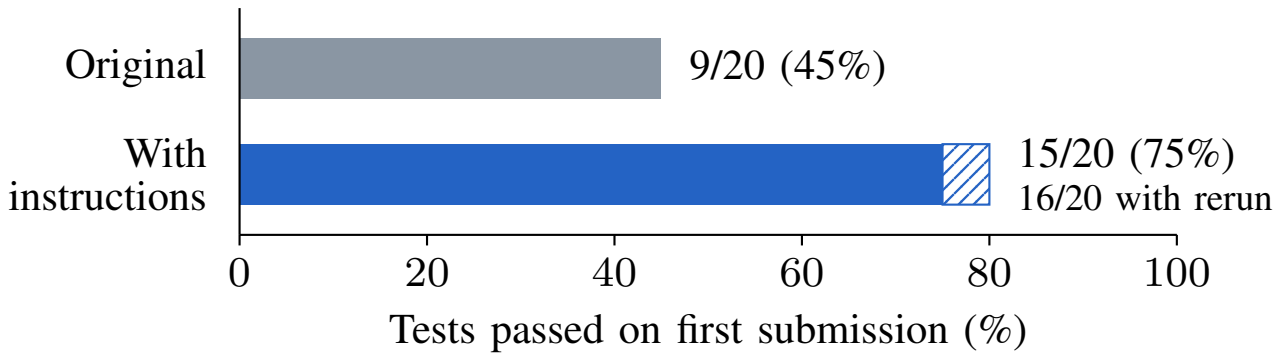}
\begin{tikzpicture}[x=0.062cm,y=1cm,font=\footnotesize]
\fill[mgBase] (0,1.05) rectangle (45,1.45);
\fill[mgAgent] (0,0.35) rectangle (75,0.75);
\path[fill=mgAgentTint,pattern={Lines[angle=45,distance=2pt,line width=.4pt]},pattern color=mgAgent] (75,0.35) rectangle (80,0.75);
\draw[mgAgent,line width=.4pt] (75,0.35) rectangle (80,0.75);
\node[anchor=east] at (-1.5,1.25) {Original};
\node[anchor=east,align=right] at (-1.5,0.55) {With\\[-1pt]instructions};
\node[anchor=west] at (46,1.25) {9/20 (45\%)};
\node[anchor=west,align=left] at (81,0.55) {15/20 (75\%)\\[-1pt]{\scriptsize 16/20 with rerun}};
\draw (0,0.15) -- (0,1.65);
\draw (0,0.15) -- (100,0.15);
\foreach \t in {0,20,...,100} \draw (\t,0.15) -- (\t,0.08) node[below=-1pt] {$\t$};
\node at (50,-0.5) {Tests passed on first submission (\%)};
\end{tikzpicture}
\caption{First-submission success across 20 matched tests rose from 45\% with the original harness to 75\% with the instructions when the interrupted run counts as a failure, a paired gain of 30 percentage points (descriptive 95\% interval 0--60). The hatched segment adds that run, which passed on rerun: 80\%, a gain of 35 points (5.3--63.6). Intervals group runs by placement.}
\label{fig:harness}
\end{figure}

\section{Harness Adaptation from Testbed Experience}
\label{sec:harness-experiment}

\subsection{Writing the instructions}

Would a notebook entry explaining how to test for receiver overload help the student diagnose the next missing signal? The instructions study asks the corresponding question for an agent. We kept the original model frozen and added written instructions to its harness, along with short summaries of its observations. We tested the instructions and summaries together.

Another AI agent, Claude Opus 5.5, drafted the instructions from training records, platform documentation, and teacher guidance. The instructions explained what the controls do and walked through two example fixes. For a new case, they guided the tested agent to inspect the starting settings, choose a change, and measure its effect before submitting. The summaries put the throughput target, fairness, unusual settings, and remaining time in one place. All of that information was already visible to the original agent.

After a model-based audit removed an unsupported recommendation, the initial instructions passed three of four training episodes.
The remaining failure prompted one revision to clarify decision order and avoid repeated ineffective changes; a second model-based audit checked the revision before we froze it.
These four episodes were development data; no separate validation-based selection was performed.
Neither the drafting model nor the auditing models saw the campaign's test records or placement identifiers.

\subsection{Matched evaluation}

We scheduled 24 matched pairs across 12 user placements and reversed the order of the two agents across runs at each placement. All tests used saturated traffic. Earlier diagnostics had shown that under moderate load some targets exceeded the traffic offered to the network. We set the schedule before writing the instructions and froze them before testing. Ten placements had appeared in earlier campaigns, although their records were excluded from developing the instructions.

The agent's clock covered model and tool execution after reset. Verification had its own time allowance. Two matched pairs were successfully rerun after infrastructure faults. A stop rule excluded two other pairs and left two unlaunched, giving 20 valid pairs across 11 placements. All four invalid attempts occurred with the instructions: three during reset and one during verification. Readiness checks exercised resets, but the reference fix had not been rechecked on every test instance.

\subsection{Results and fault-classification sensitivity}

On the first submission, nine of 20 fixes passed with the original harness and 15 passed with the instructions under the conservative scoring rule (\autoref{fig:harness}). One run explains why the scoring rule matters. Both users lost connectivity after the agent's last healthy measurement. The \gls{dt} flagged an infrastructure fault, but its recovery step made no configuration change, leaving the cause unresolved.

Counting the interrupted run as a failure, seven pairs passed only with the instructions and one only without them. The gain was 30 percentage points, with a descriptive 95\% interval of 0--60 points. The successful rerun raised the count with instructions to 16/20 and the gain to 35 points (95\% interval 5.3--63.6). A second submission added one success to each agent under the \gls{dt}'s own scoring. Both intervals group runs by placement. With only 11 placements, the size of the gain remains uncertain.

\subsection{Time and cost}

The instructions also changed how much work a fix took. Across all 20 valid pairs, median action count fell from 11.5 to four, and median agent time fell from 512 to 249 seconds. Including reset and verification, median episode time fell from 745 to 474 seconds. These figures include successful and failed fixes and exclude time spent on infrastructure reruns.

At an assumed \$2.50 per H100 hour, serving the model for the estimated 3.84-hour campaign window cost about \$9.59, including idle time. Developing and auditing the instructions required additional model calls and human effort outside that estimate. The two MIRAGE studies used different scenarios, traffic conditions, and time accounting, so their results cannot rank the two approaches by effectiveness or cost.

\section{Hardware Evaluation of the Combined Agent}
\label{sec:xchem-evaluation}

\subsection{Experimental setup}

We took the selected model adapter and instructions from MIRAGE and used them together on xCHEM without further training. An OpenAirInterface base station served two users, one with a software radio and the other with a commercial modem. The radios were connected by cable through xCHEM using fixed gains and pass-through channels. A new interface exposed five scheduling controls. Two link-adaptation controls available in MIRAGE were unavailable on hardware, even though the instructions still described them.

We chose one scenario with four misconfigured settings affecting transmission rate, retransmissions, and error targets. During development, raising the transmission-rate cap alone had failed to improve throughput. We froze the scenario before testing and ran two matched pairs with the order reversed, using one seed and a fresh reset and baseline each time. A fixed time cutoff limited the comparison to two pairs.

Each agent had one submission and a nominal four minutes to act. Changing a setting restarted the base station and required both users to reconnect. The verifier had a separate time allowance to check the running container's configuration and measure traffic received by each user. We used the same throughput, fairness, and minimum-rate thresholds as in MIRAGE, with shorter measurement windows.

\subsection{Results}

On both runs the combined agent restored all four settings in a single change. Total throughput rose from 91.8 to 118.6 Mbit/s in one run and from 94.5 to 109.7 Mbit/s in the other. Both users cleared the minimum rate and the fairness indices were 0.952 and 0.936. The original agent made partial changes but ran out of time before submitting in either run. All four runs entered the comparison without retries or human intervention.

The result shows that instructions and a model developed in software could complete this particular fix on physical radios. The interface and scenario were developed during the evaluation session, and the configuration check read the container settings. Two pairs on one configuration leave open how often the result would repeat elsewhere and how much each change contributed.

\section{Conclusion}
\label{sec:conclusion}

A wireless digital twin gives an agent a place to try a fix and gives an engineer a way to check what happened to every user. Our two MIRAGE studies show how those measurements can inform both a model update and reusable instructions. Their combination also completed two exploratory fixes on physical radios. If agents keep working in a digital twin, each verified fix can feed the next update to their instructions or weights, so they can keep improving over time. That continuing loop is the self-evolution our framework aims for; our studies take its first, developer-guided steps.

Back in the radio lab, suppose the student again sees a strong transmission, but this time reducing the receiver input level does nothing for decoding. Can they recognize when to move on from a familiar diagnosis? The corresponding test for the agent is whether it can use what it learned to diagnose an unfamiliar fault. Testing new fault mechanisms alongside earlier tasks would show whether it can gain a capability and retain what it already does well. We also plan to use checked hardware runs for further training and to evaluate repeated updates before deployment. Those evaluations should account for the computing resources and human effort each update requires.

\section*{Acknowledgment}
This work was supported in part by the National Telecommunications and Information Administration (NTIA)'s Public Wireless Supply Chain Innovation Fund (PWSCIF) under Award No. 25-60-IF011.

OpenAI Codex assisted with drafting and revising the abstract and portions of Sections I--VIII from recorded protocols and results, and with figure design and formatting.
\bibliographystyle{IEEEtran}
\bibliography{references}
\end{document}